\pdfoutput=1
\documentclass{article}

\usepackage{arxiv}
\usepackage[utf8]{inputenc}
\usepackage[T1]{fontenc}
\usepackage{amsmath}
\usepackage{newtxtext,newtxmath}
\usepackage{graphicx}
\usepackage{booktabs}
\usepackage{array}
\usepackage[labelfont=bf,labelsep=period,font=small]{caption}
\usepackage{microtype}
\usepackage[authoryear,round]{natbib}
\usepackage{url}
\usepackage[colorlinks=true,linkcolor=blue!50!black,citecolor=blue!50!black,urlcolor=blue!50!black]{hyperref}

\title{Velocity-Profile Rescheduling of Pretrained Flow-Matching Image Generators at Small Step Budgets}
\renewcommand{\shorttitle}{Velocity-Profile Rescheduling of Flow-Matching Generators}
\date{}

\author{%
  \href{https://orcid.org/0009-0002-3230-5979}{\includegraphics[scale=0.06]{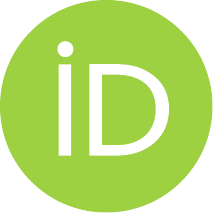}\hspace{1mm}Vitalii Bondar}
  \qquad
  \href{https://orcid.org/0000-0003-2039-2841}{\includegraphics[scale=0.06]{orcid.pdf}\hspace{1mm}Vira Babenko} \\
  Cherkasy State Technological University \\
  460 Shevchenko Blvd., Cherkasy, 18006, Ukraine \\
  \texttt{v.bondar@chdtu.edu.ua}
}
\renewcommand{\undertitle}{A Preprint\thanks{This is a preprint. The paper will be published in the proceedings of the 5th International Conference
  ``Smart Technologies in Urban Engineering'' (STUE-2026), Springer, Lecture Notes in Networks and Systems.}}

\hypersetup{
  pdftitle={Velocity-Profile Rescheduling of Pretrained Flow-Matching Image Generators at Small Step Budgets},
  pdfauthor={Vitalii Bondar, Vira Babenko},
  pdfkeywords={Velocity Scheduled Flow Matching, Sampling Schedule, Text-to-Image Synthesis, Stable Diffusion 3.5, Euler Method, Computational Cost}
}

\begin{document}
\maketitle

\begin{abstract}
Flow-matching image generators sample by integrating an ordinary differential equation, and every integration step costs one network function evaluation (NFE). The study evaluates velocity-profile rescheduling of pretrained models at small step budgets and determines how the best profile depends on the model and the budget. Unlike nonuniform grids designed for diffusion models, the grid of a pretrained flow-matching text-to-image model is set here by a polynomial velocity profile composed with the model's native time shift; this allowed nonlinear profiles to be used with Stable Diffusion 3.5 without retraining. Six profiles were tested on Stable Diffusion 3.5 Medium with the Parti and DrawBench prompts at 2--100 NFE and on a pretrained CIFAR-10 model. With 4 NFE, the ease-in-out profile raised CLIPScore on Parti and DrawBench by 1.52 and 0.94 points over the linear profile and by 3.95 and 2.87 points over the native schedule; with 6 NFE it matched the native schedule run with 8. At 16--24 NFE its images were visibly more complete and detailed, and it matched the linear profile's peak signal-to-noise ratio to the 100-NFE image with about half the steps. Braking profiles were the worst choice for Stable Diffusion 3.5 up to 24 NFE, although on CIFAR-10 a braking profile gave the best Fréchet Inception Distance from 24 NFE on. The practical significance is a saving of network evaluations at no training cost.
\end{abstract}


\section{Introduction}\label{sec:1}

Generative models of different classes can be treated as learned transformations of a simple base distribution into the data distribution \citep{bondar2026dgm}. In flow matching \citep{lipman2023flow,liu2023rectified,albergo2023stochastic}, this transformation is given by a velocity field, and an image is produced by integrating an ordinary differential equation (ODE) from noise to data. Stable Diffusion 3 \citep{esser2024sd3} and its successor 3.5 are built this way. Each integration step is a forward pass of a large network -- two passes with classifier-free guidance \citep{ho2022cfg}. The number of network function evaluations (NFE) is therefore the main cost of generation. It is also the resource that can be traded for quality at inference time without touching the model \citep{bondar2026its}. For generation services, including interactive visualization tools in architectural and urban design, every saved evaluation cuts response time and energy use. Distilled models already work with 1--4 evaluations \citep{sauer2024ladd,sauer2025add}, and at budgets this small the placement of the integration nodes matters a great deal.

For diffusion models, the placement of steps has been studied for years. \citet{nichol2021improved} combined a cosine noise schedule with strided sampling, and \citet{song2021ddim} made sampling deterministic and shorter. Karras and colleagues (\citeyear{karras2022edm}) proposed a power-law (\(\rho=7\)) discretization of noise levels that packs the steps near the data. \citet{lu2022dpmsolver} developed the higher-order DPM-Solver. \citet{lin2024flawed} showed that common noise schedules never reach pure noise and that, with their default step spacing, some samplers do not even start from the last time step. More recent methods tune the steps for a given model and budget \citep{sabour2024ays,xue2024ots}, learn solver parameters for flow models \citep{shaul2024bespoke}, or distill a new few-step network \citep{sauer2024ladd,sauer2025add}. Each of these recent methods requires an optimization or training stage of its own.

In our classification of inference-time scaling methods \citep{bondar2026its}, ODE sampling is a case of sequential refinement, and node placement is the policy that spreads a fixed budget of evaluations along the trajectory. For flow matching with a linear interpolant, this policy can be changed without any training. The velocity scheduled flow matching (VSFM) method \citep{bondar2026vsfm} replaces the constant conditional velocity with a time-dependent one given by a velocity profile. On CIFAR-10, this rescheduling lowered the Fréchet Inception Distance (FID) at 32--100 NFE; braking profiles, whose velocity drops toward the data, did best. Whether it carries over to a large latent model that already has its own nonuniform schedule was not known. Nor was it known how it behaves at 2--24 NFE, where the savings are largest, and whether another model favors the same profiles.

The aim of this work is to evaluate training-free rescheduling of pretrained flow-matching image generators by velocity profiles at small step budgets and to determine how the best profile depends on the model and the budget. To achieve this aim, the following tasks were set: (1) to represent the rescheduling of a pretrained text-to-image model as a composition of a velocity profile and the native time shift; (2) to evaluate six polynomial profiles on Stable Diffusion 3.5 Medium by prompt alignment and by convergence of the images; (3) to compare the results with a pretrained CIFAR-10 model; (4) to give practical recommendations on the choice of a profile.

\section{Research Methodology}\label{sec:2}

\subsection{Velocity Profiles and Rescheduling of a Trained Network}\label{sec:2.1}

Following \citet{bondar2026vsfm}, we build the rescheduling on VSFM. A velocity profile \(v(t)\ge0\), \(t\in[0,1]\), integrates to one, and its integral \(\alpha(t)=\int_0^t v(u)\,du\), the movement profile, grows from 0 to 1. VSFM replaces the constant conditional velocity \(x_1-x_0\) of standard flow matching, where \(x_0\sim\mathcal{N}(0,I)\) is noise and \(x_1\) a data point, with \(v(t)(x_1-x_0)\). The sample then stays on the same straight segment, at \(x_0+\alpha(t)(x_1-x_0)\), and only its speed changes. The linear interpolant \(x_\tau=x_0+\tau(x_1-x_0)\), on which a network \(v_\theta(x,\tau)\) is trained, passes this point at \(\tau=\alpha(t)\). The network is therefore queried at the reparameterized time, and its output is scaled by the profile \citep{bondar2026vsfm}:

\begin{equation}
\tilde v(x,t)=v(t)\,v_\theta\big(x,\alpha(t)\big).
\label{eq:1}
\end{equation}

The substitution \(\tau=\alpha(t)\), \(d\tau=v(t)\,dt\) turns \(dx/dt=\tilde v(x,t)\) back into \(dx/d\tau=v_\theta(x,\tau)\), the equation the network was trained for. The profile thus leaves the exact solution unchanged and alters only its discretization. On the uniform grid \(t_i=i/N\), the Euler method with the exact increments \(\alpha(t_{i+1})-\alpha(t_i)\) reads

\begin{equation}
x_{i+1} = x_i + v_\theta\big(x_i, \alpha(t_i)\big)\,\big(\alpha(t_{i+1})-\alpha(t_i)\big), \quad i=0,\dots,N-1,
\label{eq:2}
\end{equation}

which is the ordinary Euler method of the trained network on the nonuniform grid \(\tau_i=\alpha(i/N)\), with the same \(N\) evaluations. The six profiles in Table~\ref{tab:profiles} are polynomials borrowed from motion planning, each fixed by boundary conditions on \(\alpha\) and its derivatives. The braking ones (uniform deceleration, coasting, smooth landing) start fast and slow down to zero at the data end. The symmetric ones (ease-in-out, minimum jerk) have zero velocity at both ends.

\subsection{Composition with the Native Time Shift of Stable Diffusion 3.5}\label{sec:2.2}

Stable Diffusion 3 is trained on the same straight path, written in the noise level \(\sigma=1-\tau\) (\(\sigma=1\) is pure noise, \(\sigma=0\) the image), and the network takes \(\sigma\) as its time input \citep{esser2024sd3}; version 3.5 keeps this formulation. The diffusers sampler moves from \(\sigma_i\) to \(\sigma_{i+1}\) with the velocity predicted at \(\sigma_i\), which is Eq.~\eqref{eq:2} written in \(\sigma\). For high-resolution images, it also applies the resolution-dependent time shift of \citet{esser2024sd3}

\begin{equation}
S_s(\sigma)=\frac{s\,\sigma}{1+(s-1)\,\sigma},
\label{eq:3}
\end{equation}

with \(s=3\). In the diffusers library (version 0.35.2), the shift is applied to user-defined noise levels as well, and \(\sigma_N=0\) is appended. When the levels \(1-\alpha(i/N)\) are passed, the sampler therefore visits \(\sigma_i=S_3\big(1-\alpha(i/N)\big)\). The shift maps \([0,1]\) onto itself and keeps both ends, so this is again Eq.~\eqref{eq:2}, now with the composed movement profile and velocity

\begin{equation}
\alpha_s(t)=1-S_s\big(1-\alpha(t)\big),\qquad v_s(t)=S_s'\big(1-\alpha(t)\big)\,v(t),\qquad S_s'(\sigma)=\frac{s}{\big(1+(s-1)\sigma\big)^2}.
\label{eq:4}
\end{equation}

The composed profile is again a valid movement profile, and the network still receives its time in the parameterization it was trained in. Since \(S_s'(1)=1/s\) and \(S_s'(0)=s\), the shift divides the velocity at the noise end by \(s\) and multiplies it by \(s\) at the data end. For the linear profile and \(s>1\), \(v_s\) grows from \(1/s\) to \(s\), and \(v_s(0)\,v_s(1)=1\), so shorter steps at the noise end always come with longer steps at the data end. A symmetric profile has \(v(0)=v(1)=0\), so \(v_s\) vanishes at both ends. At \(N=16\) and \(N=24\), the last step of the linear profile covers 16.7\% and 11.5\% of the noise range, that of ease-in-out 3.3\% and 1.5\%, and that of minimum jerk 0.7\% and 0.2\%.

The default schedule of the pipeline, called native below, is built differently. Its \(N\) nodes are spread uniformly from 1 to \(\sigma_{\min}\approx0.003\) before the shift, and the last node lands at \(\sigma\approx0.009\) for any \(N\); with \(N=4\) (Table~\ref{tab:profiles}) the fourth network call covers only 0.9\% of the noise range.

\begin{table}[t]
\caption{Velocity profiles and the noise levels visited by the 4-step sampler of Stable Diffusion 3.5 (\(\sigma_0=1\) and \(\sigma_4=0\) for all schedules).}
\label{tab:profiles}
\centering
\begin{tabular}{lcc@{\hspace{2em}}ccc}
\toprule
Schedule & \(\alpha(t)\) & \(v(0)\) & \(\sigma_1\) & \(\sigma_2\) & \(\sigma_3\) \\
\midrule
native & -- & -- & 0.858 & 0.602 & 0.009 \\
linear & \(t\) & 1 & 0.900 & 0.750 & 0.500 \\
uniform deceleration & \(2t-t^2\) & 2 & 0.794 & 0.500 & 0.167 \\
coasting & \((3t-t^3)/2\) & 1.5 & 0.838 & 0.577 & 0.220 \\
smooth landing & \(1-(1-t)^3\) & 3 & 0.686 & 0.300 & 0.045 \\
ease-in-out & \(3t^2-2t^3\) & 0 & 0.942 & 0.750 & 0.357 \\
minimum jerk & \(10t^3-15t^4+6t^5\) & 0 & 0.963 & 0.750 & 0.257 \\
\bottomrule
\end{tabular}
\end{table}

\subsection{Experimental Setup}\label{sec:2.3}

Text-to-image runs used Stable Diffusion 3.5 Medium in half precision at the default 1024$\times$1024 resolution and guidance scale (7.0) of the diffusers pipeline (transformers 4.57.2, torchmetrics 1.8.2). NFE here counts sampler steps; with guidance, a step is one batched conditional and unconditional pass. Every schedule was run at NFE \(\in\{2, 4, 6, 8, 10, 12, 16, 20, 24, 50, 100\}\) with one image per prompt. Before each schedule and NFE, the generator was reseeded with seed 42, so all schedules started from the same noise and the comparison is paired. The prompts were all 1,632 PartiPrompts (\citealp{yu2022parti}; hereafter Parti) and all 200 DrawBench prompts \citep{saharia2022imagen}. CLIPScore \citep{hessel2021clipscore} on the torchmetrics scale (100~$\times$ cosine similarity) was computed with the CLIP ViT-L/14 encoder \citep{radford2021clip} for Parti and with Long-CLIP-L \citep{zhang2025longclip} for DrawBench; scores on the two sets are therefore not compared with each other.

Since a profile changes only the discretization (Section~\ref{sec:2.1}), all schedules approach the same image as NFE grows, and the distance to the 100-NFE image reflects the discretization error. To measure it, the images saved in the CLIPScore runs for the first 50 prompts of each set were compared with the 100-NFE image of the linear profile for the same prompt and noise, using the peak signal-to-noise ratio (PSNR) on 256$\times$256 copies. Such a reference favors the linear profile and is not fully converged: the 100-NFE images of the linear and ease-in-out profiles agreed at only 19.9 dB on DrawBench and 21.7 dB on Parti. Taking the ease-in-out image as the reference did not change the ranking. Images for coasting and smooth landing were not saved, so here uniform deceleration stands for the braking profiles.

The second model was an I-CFM UNet that we trained on the linear interpolant with the public TorchCFM code and its default CIFAR-10 recipe of 400,000 steps \citep{tong2024cfm}. It was sampled by Eq.~\eqref{eq:2} at NFE \(\in\{2, 4, 6, 8, 10, 12, 16, 24, 32, 50, 100\}\). FID \citep{heusel2017fid} was computed for 50,000 images against the statistics of the CIFAR-10 training set \citep{krizhevsky2009cifar} with clean-fid \citep{parmar2022cleanfid} in the legacy TensorFlow mode.

\section{Results and Discussion}\label{sec:3}

\subsection{Prompt Alignment of Stable Diffusion 3.5}\label{sec:3.1}

\begin{figure}[t]
\centering
\includegraphics[width=\linewidth]{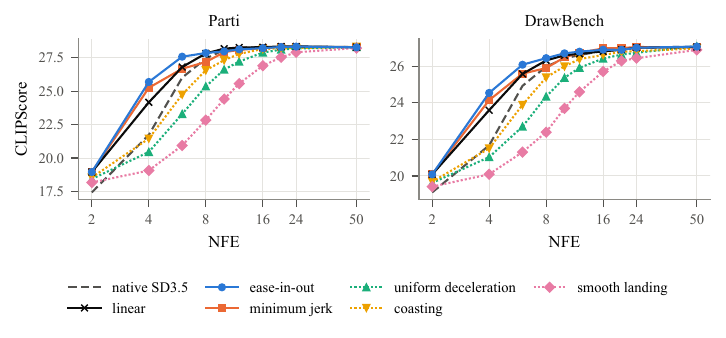}
\caption{CLIPScore of Stable Diffusion 3.5 Medium versus NFE for the native schedule and six velocity profiles.}
\label{fig:clipscore}
\end{figure}

Table~\ref{tab:clipscore} lists CLIPScore at 4, 6, 8, and 12 NFE, and Fig.~\ref{fig:clipscore} covers the range up to 50 NFE. At 2 NFE, the linear and both symmetric profiles pass through \(\alpha(1/2)=1/2\). Their grids coincide, and so do the scores (18.95 on Parti, 20.08 on DrawBench), which also confirms that the comparison is paired.

\begin{table}[t]
\caption{CLIPScore of Stable Diffusion 3.5 Medium (guidance 7.0) by prompt set and NFE; best values in bold.}
\label{tab:clipscore}
\centering
\begin{tabular}{l*{4}{c}@{\hspace{1.5em}}*{4}{c}}
\toprule
 & \multicolumn{4}{c}{Parti} & \multicolumn{4}{c}{DrawBench} \\
\cmidrule(lr){2-5}\cmidrule(lr){6-9}
Schedule & 4 & 6 & 8 & 12 & 4 & 6 & 8 & 12 \\
\midrule
native & 21.74 & 26.01 & 27.44 & 28.25 & 21.67 & 24.93 & 25.98 & 26.62 \\
linear & 24.17 & 26.80 & 27.82 & \textbf{28.26} & 23.60 & 25.58 & 26.32 & 26.69 \\
uniform deceleration & 20.46 & 23.29 & 25.36 & 27.21 & 21.03 & 22.70 & 24.34 & 25.92 \\
coasting & 21.46 & 24.75 & 26.57 & 27.79 & 21.51 & 23.89 & 25.39 & 26.39 \\
smooth landing & 19.07 & 20.94 & 22.83 & 25.57 & 20.09 & 21.30 & 22.40 & 24.60 \\
ease-in-out & \textbf{25.69} & \textbf{27.58} & \textbf{27.86} & 28.13 & \textbf{24.54} & \textbf{26.09} & \textbf{26.44} & \textbf{26.80} \\
minimum jerk & 25.25 & 26.68 & 27.18 & 28.09 & 24.15 & 25.60 & 25.90 & 26.73 \\
\bottomrule
\end{tabular}
\end{table}

With 4 NFE, ease-in-out scored highest on both sets, 25.69 on Parti and 24.54 on DrawBench, versus 24.17 and 23.60 for the linear profile and 21.74 and 21.67 for the native schedule. Minimum jerk came second. Six steps were enough for ease-in-out to reach 27.58 and 26.09, the level of the native schedule with 8 steps (27.44 and 25.98), so the same prompt alignment cost 25\% fewer evaluations. The lead held at 8 NFE. At 10--12 NFE it remained on DrawBench, whereas on Parti ease-in-out fell 0.11--0.20 below the linear profile and the native schedule. From 16 NFE on, CLIPScore saturated, and the native, linear, ease-in-out, and minimum-jerk schedules differed by no more than 0.17. A repeated run of four schedules at 4 and 8 NFE, with per-prompt scores stored, gave the same ranking. A paired bootstrap over prompts gave, at 4 NFE, a gain of ease-in-out over the native schedule of 4.01 (95\% CI 3.77--4.23) on Parti and 2.44 (2.08--2.79) on DrawBench, and over the linear profile of 1.40 (1.22--1.60) and 0.75 (0.46--1.05); at 8 NFE its lead over the linear profile shrank to 0.24 and 0.22, both still significant.

Braking profiles were the worst schedules at every budget from 4 to 24 NFE on both sets. At 4 NFE they were at or below the level of the native schedule, and from 6 NFE on clearly below it. At 4--8 NFE their order followed the initial velocity: coasting (\(v(0)=1.5\)) was ahead of uniform deceleration (\(v(0)=2\)), and smooth landing (\(v(0)=3\)) came last. With \(N=4\), their first step from pure noise is 1.6--3.1 times longer in \(\sigma\) than that of the linear profile, and for ease-in-out and minimum jerk only 0.58 and 0.37 times as long (Table~\ref{tab:profiles}). Apparently, for this model an error made in a long first step cannot be repaired by short steps near the data.

The native schedule lagged behind the linear profile at 4--8 NFE and caught up only at 12 NFE on Parti and 16 NFE on DrawBench. Table~\ref{tab:profiles} shows why. Its last node is always near 0.009, so one of the \(N\) calls changes the image very little, and this loss shrinks as \(1/N\). \citet{lin2024flawed} described a similar flaw of diffusion pipelines at the noise end of the trajectory; here it is at the data end.

\subsection{Image Convergence of Stable Diffusion 3.5}\label{sec:3.2}

Although CLIPScore saturated, the images kept changing. According to Table~\ref{tab:psnr}, ease-in-out is closer to the 100-NFE image than the linear profile at every budget from 8 to 50 NFE. At 24 NFE it reached 16.1 dB on DrawBench and 18.3 dB on Parti versus 12.6 and 12.4 dB for the linear profile, and it was closer for 84\% and 96\% of the prompts. Ease-in-out with 24 NFE, roughly half the steps, was as close to the reference as the linear profile with 50 NFE (16.1 vs.~15.9 dB and 18.3 vs.~15.7 dB), and with 16 NFE it already beat the linear profile with 24 NFE. Minimum jerk gave similar values from 10 NFE on. The native schedule stayed within 0.16 dB of the linear profile, and uniform deceleration converged slowest.

\begin{table}[t]
\caption{Mean PSNR (dB) to the 100-NFE image of the linear profile, first 50 prompts of each set; best values in bold.}
\label{tab:psnr}
\centering
\begin{tabular}{l*{4}{c}@{\hspace{1.5em}}*{4}{c}}
\toprule
 & \multicolumn{4}{c}{DrawBench} & \multicolumn{4}{c}{Parti} \\
\cmidrule(lr){2-5}\cmidrule(lr){6-9}
Schedule & 8 & 16 & 24 & 50 & 8 & 16 & 24 & 50 \\
\midrule
native & 10.84 & 11.34 & 12.45 & 15.74 & 11.10 & 11.70 & 12.21 & 15.61 \\
linear & 10.90 & 11.43 & 12.61 & 15.85 & 11.14 & 11.74 & 12.36 & 15.74 \\
uniform deceleration & 10.76 & 10.92 & 11.18 & 12.83 & 10.92 & 11.13 & 11.54 & 12.50 \\
ease-in-out & \textbf{11.69} & \textbf{13.74} & 16.09 & \textbf{20.69} & 12.33 & 16.33 & 18.30 & \textbf{22.17} \\
minimum jerk & 10.75 & 13.62 & \textbf{16.17} & 19.47 & \textbf{13.65} & \textbf{16.35} & \textbf{18.74} & 21.02 \\
\bottomrule
\end{tabular}
\end{table}

\begin{figure}[t]
\centering
\includegraphics[width=0.9\linewidth]{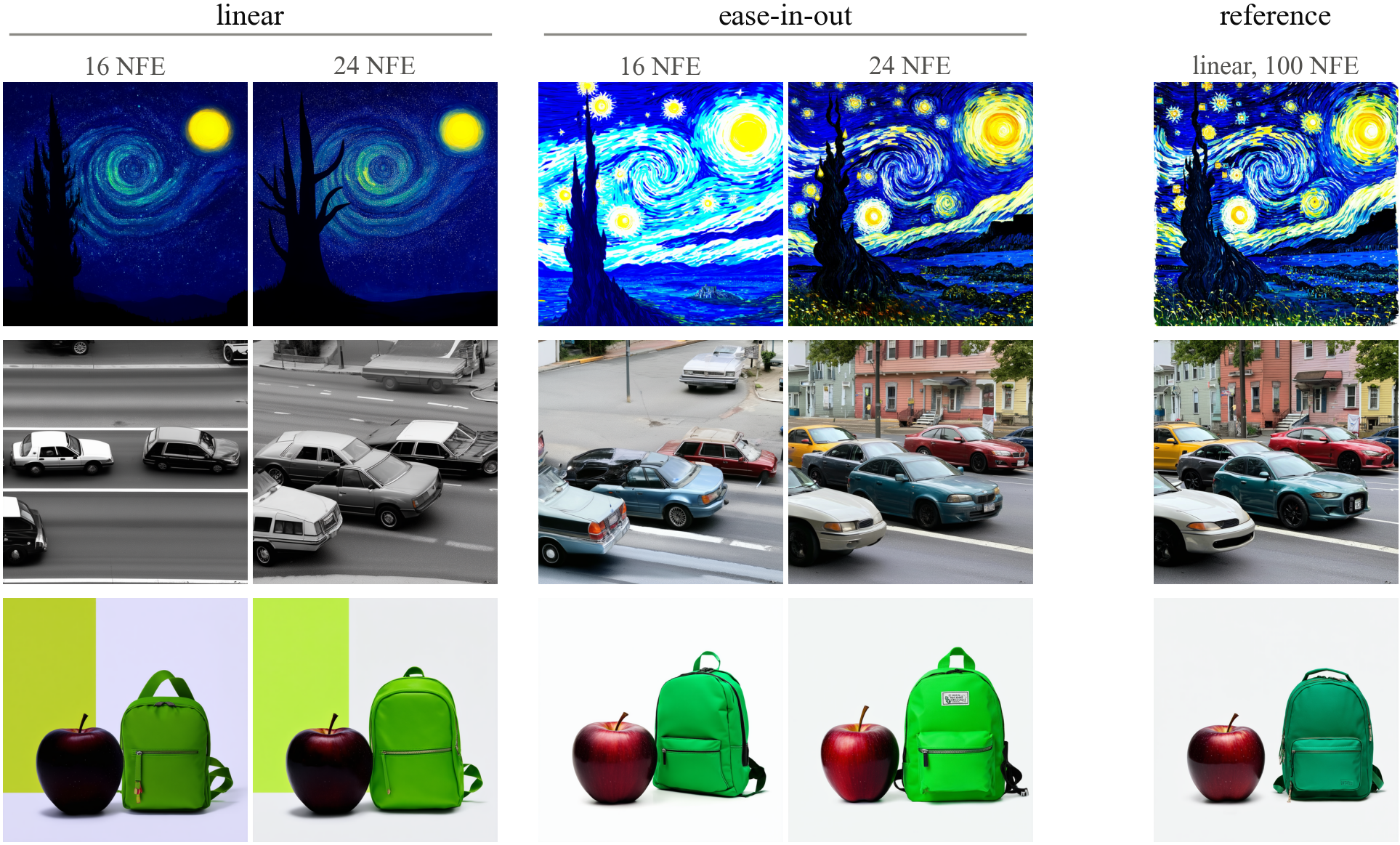}
\caption{Images generated by Stable Diffusion 3.5 Medium under the linear and ease-in-out profiles and the 100-NFE reference for the prompts ``The Starry Night'' (Parti), ``Five cars on the street.'' and ``A black apple and a green backpack.'' (DrawBench); same initial noise in each row.}
\label{fig:gallery}
\end{figure}

Fig.~\ref{fig:gallery} shows three of these prompts. With the linear profile, the images at 16 and 24 NFE look unfinished. The painting is dark and has neither the brushwork nor the stars, the street is almost monochrome with the cars placed differently, and a flat color panel remains behind the still life. Ease-in-out brings in the details of the 100-NFE image by 16 NFE, and at 24 NFE its composition, colors, and background match the reference, though the colors may be more saturated (third row). For these prompts the PSNR at 24 NFE is 14.0, 18.4, and 14.1 dB for ease-in-out and 9.0, 12.7, and 9.8 dB for the linear profile.

The slow convergence of the linear profile agrees with its long last step (Section~\ref{sec:2.2}). Still, a short last step is not enough. Uniform deceleration ends with 1.2\% and 0.5\% of the noise range at 16 and 24 NFE, less than ease-in-out, and yet converged slowest, because its first steps are long. Only the symmetric profiles keep the steps short at both ends. For Stable Diffusion 3.5, ease-in-out was the better choice over the whole studied range of 4--50 NFE, with the best prompt alignment at 4--8 NFE and the closest images to the 100-NFE result at 8--50 NFE.

\subsection{Pretrained CIFAR-10 Model}\label{sec:3.3}

FID of the pretrained I-CFM model is given in Table~\ref{tab:cifar}. At 2 NFE, the three coinciding grids gave 169.02, 168.88, and 169.04, so differences of about 0.1\% are sampling noise. With 4 NFE, ease-in-out reached 48.41, 10.0\% below the linear profile's 53.77, whereas coasting and uniform deceleration raised FID to 70.48 and 81.06. At 6 and 8 NFE, ease-in-out and the linear profile were within 0.6\% of each other; at 12 and 16 NFE, ease-in-out was ahead again ($-$5.1\% and $-$9.7\%). At 24 NFE, coasting was the best (6.27 vs.~6.32 for ease-in-out), and at 32--100 NFE, coasting and uniform deceleration stayed ahead, as reported earlier \citep{bondar2026vsfm}.

\begin{table}[t]
\caption{FID of the pretrained I-CFM model on CIFAR-10 by NFE (50,000 samples; lower is better).}
\label{tab:cifar}
\centering
\begin{tabular}{lcccccc}
\toprule
Profile & 4 & 6 & 8 & 12 & 16 & 24 \\
\midrule
linear & 53.77 & 26.71 & \textbf{18.05} & 11.76 & 9.40 & 7.40 \\
uniform deceleration & 81.06 & 48.01 & 31.04 & 16.55 & 10.99 & 7.04 \\
coasting & 70.48 & 38.82 & 23.99 & 12.99 & 9.30 & \textbf{6.27} \\
smooth landing & 108.69 & 70.29 & 49.92 & 28.62 & 18.13 & 10.29 \\
ease-in-out & \textbf{48.41} & \textbf{26.68} & 18.16 & \textbf{11.16} & \textbf{8.49} & 6.32 \\
minimum jerk & 60.68 & 34.16 & 22.11 & 12.88 & 9.35 & 6.71 \\
\bottomrule
\end{tabular}
\end{table}

On CIFAR-10, braking profiles paid off only at larger budgets. At 4 NFE ease-in-out was the best for both models. Without a time shift, the first step of a braking profile at \(N=4\) is 1.5--2.3 times longer than that of the linear profile, and the local truncation error grows with the squared step size \citep{bondar2026vsfm}; with more steps, the short final steps near the data matter more.

\subsection{Practical Recommendations and Limitations}\label{sec:3.4}

In a diffusers pipeline, rescheduling only means passing the values \(1-\alpha(i/N)\) as custom noise levels. For Stable Diffusion 3.5, we recommend ease-in-out instead of the native schedule at 4--50 NFE, keeping in mind possible oversaturation at 16--24 NFE, and advise against braking profiles. Because the best profile depends on the model, it is worth comparing the candidates at the target NFE on a few hundred prompts.

The evaluation relied on CLIPScore and on PSNR to a 100-NFE reference; we ran no human preference study. The convergence analysis covered 50 prompts per set, with one seed per prompt. Only the Euler method and the default shift \(s=3\) were studied, and the profiles were not compared with optimized schedules \citep{sabour2024ays,xue2024ots} or with distilled few-step models.

\section{Conclusion}\label{sec:4}

The integration grid of a pretrained flow-matching text-to-image model was rescheduled without retraining by composing a velocity profile with the native time shift of the model (Eq.~\eqref{eq:4}); this analysis also showed that the native schedule of Stable Diffusion 3.5 spends its last network call on 0.9\% of the noise range. On this model, ease-in-out gave the best prompt alignment at 4--8 NFE (at 4 NFE, +1.52 and +0.94 CLIPScore over the linear profile and +3.95 and +2.87 over the native schedule) and with 6 NFE matched the native schedule run with 8. Its 16--24 NFE images were visibly more complete, and it matched the linear profile's PSNR with about half the steps. On CIFAR-10 it cut FID by 10.0\% at 4 NFE, while braking profiles, the worst for Stable Diffusion 3.5, gave the best FID from 24 NFE on. The scientific novelty is that, unlike nonuniform grids built for diffusion models, the grid is defined by a velocity profile composed with the native time shift; this made it possible to establish that for Stable Diffusion 3.5 a symmetric profile, ease-in-out, is preferable at 4--50 NFE, while the benefit of braking profiles depends on the model. The practical significance is a training-free way to reach a given quality with fewer network evaluations. Further work will add a human preference study and test higher-order solvers.

\textbf{Disclosure of Interests.} The authors have no competing interests to declare that are relevant to the content of this article.

\end{document}